\documentclass[11pt,a4paper]{article}
\usepackage[T1]{fontenc}
\usepackage[utf8]{inputenc}
\usepackage{lmodern}
\usepackage[margin=1in]{geometry}
\usepackage{microtype}
\usepackage{amsmath}
\usepackage{booktabs}
\usepackage{caption}
\usepackage{graphicx}
\usepackage{authblk}
\usepackage[round,authoryear]{natbib}
\usepackage{url}
\usepackage[hidelinks]{hyperref}
\title{Agentic AI in System Identification:\\ An Extensive Benchmark Study}
\author[1,2]{Matteo Rufolo\thanks{E-mail: \texttt{matteo.rufolo@supsi.ch}}}
\author[1]{Dario Piga}
\author[1]{Marco Forgione}
\affil[1]{University of Applied Sciences and Arts of Southern Switzerland, Department of Innovative Technologies, IDSIA-SUPSI, Lugano, Switzerland}
\affil[2]{Università della Svizzera Italiana, Faculty of Informatics, Lugano, Switzerland}

\date{}

\begin{document}
\maketitle

\begin{abstract}
Agents based on large language models are increasingly used to automate scientific workflows, from literature review to experimentation and data analysis.
In system identification, the recently developed Autonomous System Identification Agent (ASIA) has shown promise in automating the design and training of dynamical models.
This paper assesses the versatility of ASIA across ten benchmark problems from the Nonlinear Benchmark repository using a fixed search protocol and computational budget.
For each benchmark, ASIA adapts its search strategy, proposing architectures and training procedures that range from physics-informed and grey-box models to black-box neural networks.
The resulting models achieve performance competitive with the state of the art on nearly all benchmarks, demonstrating ASIA's ability to address heterogeneous nonlinear system identification problems.
\end{abstract}


\section{Introduction}

System identification pipelines require a sequence of interdependent design decisions: the choice of model class (e.g., state-space, black-box neural, physics-based, or hybrid), its architectural hyperparameters, and the training procedure that fits it to data.
For linear systems this space is comparatively well understood, but nonlinear system identification entails a much larger and more heterogeneous configuration space, whose optimal region typically differs from one system to another depending on the type of nonlinearity (hysteresis, saturation, hard nonlinear feedback, chaos, limit cycles, etc.).
In practice, this search space is explored manually by expert researchers through trial and error, guided by domain knowledge and intuition.

Recent work has proposed partial automation of the data-driven modelling pipeline taking advantage of large language models (LLMs) acting as autonomous coding agents~\citep{lu2024aiscientist,huang2024mlagentbench}.
In system identification, the ASIA agentic AI framework was recently introduced by~\citet{piga2026asia}.
In this framework, an LLM iteratively proposes, implements, and evaluates modelling and training configurations, while the evaluation pipeline remains fixed and immutable throughout the search.
ASIA was validated on two case studies: a cascaded two-tank system~\citep{schoukens2017three} and a nano-drone flight-dynamics benchmark~\citep{busetto2026nonlinear}, where it autonomously discovered competitive architectures, including physics-informed recurrent structures and custom training schedules, without being explicitly instructed to do so.

While encouraging, these results raise a question that two benchmarks alone cannot answer:

\emph{Does an agentic search framework generalise across the diverse landscape of nonlinear dynamical systems that are relevant to the identification community, or does its apparent success depend on properties specific to the systems it was first tested on?}

Existing agentic-AI-for-science studies, including ASIA itself, tend to report results on a small number of problem
instances, which makes it difficult to discern genuine methodological robustness from statistical fluctuations.

This gap mirrors a broader and long-standing issue in system identification research: individual methods are often benchmarked against a restricted number of case studies,
making extensive cross-method and cross-system comparisons cumbersome.

A recent effort by~\citet{champneys2024baseline} conducted a systematic evaluation of classical and deep-learning identification methods, providing baseline implementations and detailed results across five popular benchmark problems.
Following the same rationale, we perform an analogous systematic evaluation of the agentic framework ASIA.
We apply ASIA to ten nonlinear system identification benchmarks from the Nonlinear Benchmark repository~\citep{nonlinearbenchmark}, using a common agentic search protocol and computational budget.
The suite includes the hysteretic Bouc--Wen system~\citep{schoukens2017three}; the block-oriented Wiener--Hammerstein (WH)~\citep{schoukens2009wiener}, parallel WH~\citep{schoukens2015parametric}, and WH with process noise~\citep{schoukens2017three}; the friction-dominated EMPS~\citep{janot2019data}; the Industrial Coupled Electric Drives (CED)~\citep{wigren2013three} and Industrial Robot Arm~\citep{weigand2023dataset}; the feedback/resonant Silverbox~\citep{wigren2013three} and Fine Steering Mirror~\citep{floren2024data}; and the high-dimensional F16 ground vibration test~\citep{noel2017f}.
Our goal is to characterise the agent's behaviour \emph{across} this suite: the kinds of dynamics on which it reliably converges to competitive or state-of-the-art solutions, the cases in which it systematically underperforms relative to specialised baselines, and the recurring modelling strategies (e.g., inductive biases, hybrid physics/black-box structures, and training-schedule modifications) that it independently rediscovers across unrelated systems.
This shifts the contribution from a feasibility demonstration to an empirical characterisation of how agentic search behaves across a wide and realistic range of nonlinear dynamics.

The contributions of this paper are as follows:
\begin{itemize}
    \item We evaluate ASIA on a substantially larger and more diverse set of nonlinear system identification benchmarks than previously reported.
    \item We report a systematic comparison between the models discovered by ASIA and the baseline and state-of-the-art results reported in the literature for each benchmark, quantifying where agentic search matches, exceeds, or falls short of specialised methods.
    \item We analyse the search trajectories over the different benchmarks to discover recurring patterns in the agent's modelling choices, and, drawing on the agent's own experiment logs, explain when and why agentic AI search succeeds or fails.
\end{itemize}

\section{ASIA: An Agentic Framework for System Identification}
\label{sec:framework}
This section summarises the ASIA framework originally presented in~\citet{piga2026asia}.

\paragraph{Problem formulation.} Consider an input-output dataset $\mathcal{D} = \{(u_t, y_t)\}_{t=1}^{T}$ recorded from an unknown dynamical system, split into a training set $\mathcal{D}_{tr}$ and a test set $\mathcal{D}_{te}$.
The training set is further divided into $K$ train/validation folds $(\mathcal{D}_{tr}^{(k)}, \mathcal{D}_{val}^{(k)})$, $k=1,\dots,K$.
We call \emph{configuration} $\theta$ the collection of all choices a practitioner could make to obtain a model from data: the model class (e.g., recurrent network, state-space model, physics-based ODE, or a combination of these), its structural hyperparameters (e.g., state dimension, depth, width), the fitting procedure (e.g., loss function, optimiser, learning-rate schedule, regularisation), etc.
Each configuration is scored by its average validation loss
\begin{equation}
V(\theta) = \frac{1}{K}\sum_{k=1}^{K} \mathcal{L}\big(\theta;\, \mathcal{D}_{tr}^{(k)}, \mathcal{D}_{val}^{(k)}\big),
\label{eq:cv}
\end{equation}
where $\mathcal{L}$ is the benchmark-specific simulation error of the model obtained with $\theta$ on $\mathcal{D}_{tr}^{(k)}$ and evaluated on $\mathcal{D}_{val}^{(k)}$.
Identification then amounts to finding a configuration with small $V(\theta)$.
Unlike the finite-dimensional spaces handled by grid search or Bayesian optimisation, the set of admissible configurations is open-ended, since in principle any piece of modelling or training code defines a candidate.

\paragraph{Agentic search.} ASIA tackles this search with an LLM coding agent, following the \emph{autoresearch} scheme of~\citet{karpathy_autoresearch}.
The agent works in a folder containing four elements: (i) a plain-text \emph{task description}, stating the identification problem, the available signals,
any prior knowledge about the system, and the rules of the search; (ii) \emph{fixed scripts} that build the folds and define $V(\theta)$, which the agent may run but not edit, so that every attempt is scored in the same way;
(iii) the \emph{model structure}, initially a black-box model shared by all benchmarks (a single-layer LSTM with 32 hidden units),
and the \emph{training code}, both of which the agent is free to rewrite; and (iv) an \emph{experiment log}, in which each attempt is recorded by the agent together with its score and a short note on the underlying hypothesis.
At every iteration, the agent rereads the experiment log, decides on a modification, implements it, runs a new experiment, and appends the result to the log.
In the first iterations, the agent is asked to explore significantly different model structures, such as black-box, white-box and hybrid ones, rather than focusing on a single one, and only afterwards to refine the most promising candidates.
The loop stops when the run budget is exhausted, and the configuration with the lowest $V(\theta)$ is retained.
The test set $\mathcal{D}_{te}$ is never accessed during the search and is used only once, at the end, to evaluate the retained model.

Compared with~\citet{piga2026asia}, the agent is also given, for each benchmark, a white-box model that follows the physics-based description of the corresponding reference paper.
Besides the LSTM starting model, the agent may thus keep and tune the white-box model, drop it, or turn it into a grey-box structure, e.g., by learning a neural correction on top of it.
Each search is allowed up to 20 runs instead of 15, while the one-hour training budget per run is unchanged.

\section{Experimental Setup and Results}

To assess the adaptability of ASIA, all ten benchmarks are run using the same agentic framework introduced in Section~\ref{sec:framework}, with modifications restricted to benchmark-specific elements: the task description, data preprocessing and folds, evaluation metric, and initial white-box model.
For each benchmark, the task description summarises the system and the main modelling insights of its reference paper, and points the agent to the corresponding white-box implementation.
The cross-validation folds are built from the training records only, by splitting them into contiguous segments or, where several training experiments are available, by holding out one experiment at a time.

Each search draws on two kinds of computational resources:

\begin{itemize}
    \item \textbf{Local resources.} The code produced by the agent is executed locally to train and evaluate each candidate model. All training runs were performed on a single NVIDIA RTX 3090 GPU.
    \item \textbf{Remote resources.} Claude Code, powered by Claude Sonnet~5, reads the experiment log, reasons about the next modification, and writes the corresponding code, but performs no training. We quantify remote resource usage in terms of processed tokens.
\end{itemize}
As an example, we report the usage of one complete search on the Wiener--Hammerstein benchmark.
The search took 13.25\,h of wall-clock time, dominated by local training and evaluation of the candidate models, with the agent mostly idle waiting for the results.
Remotely, the agent made 139 API calls, processing about $2.1\times10^{7}$ cache-read, $3.0\times10^{5}$ cache-write and $2.8\times10^{2}$ fresh input tokens, and generating about $6.6\times10^{4}$ output tokens.
At the Sonnet~5 API list prices (\$2 and \$10 per million input and output tokens, \$0.20 per million cache-read tokens, and \$2.50--\$4.00 per million cache-write tokens), this corresponds to \$5.60--\$6.10.

\begin{figure}[tbp]
    \centering
    \includegraphics[width=\linewidth]{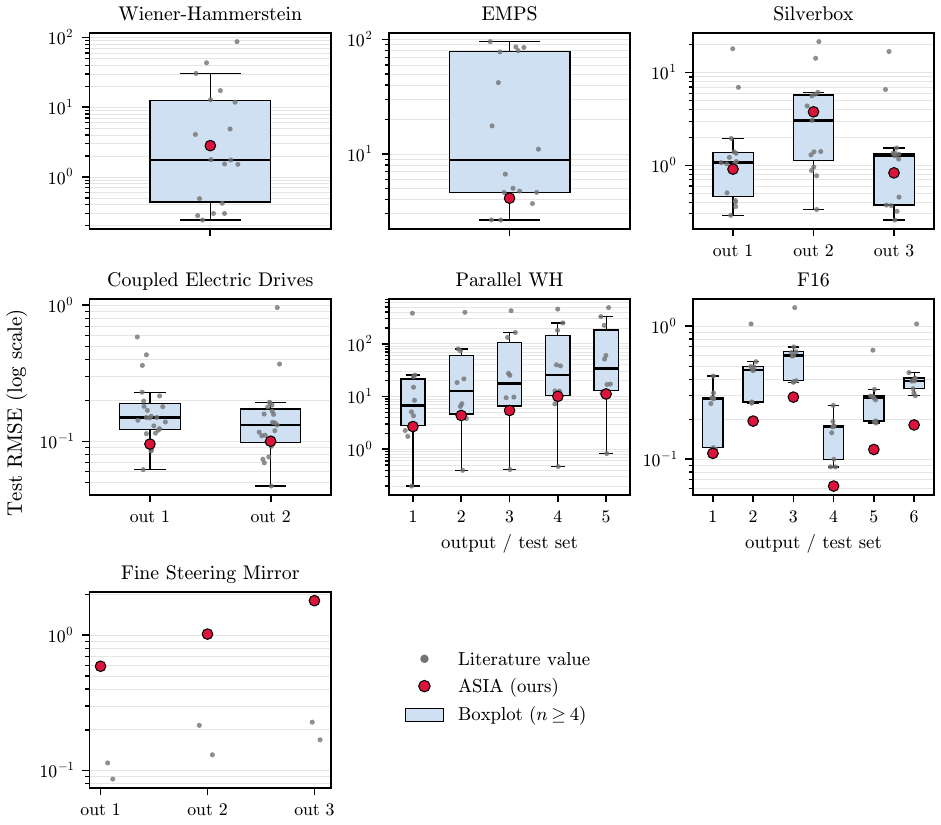}
    \caption{Test RMSE achieved by ASIA (red) against the distribution of
    leaderboard-reported results for the
    seven benchmarks hosted with a standardised testing repository and
    public leaderboard. Each panel corresponds to one benchmark; multiple
    boxes per panel correspond to distinct model outputs or multiple test sets. RMSE is shown on
    a log scale, in the units specified by each benchmark's leaderboard.}
    \label{fig:bench_comparison}
\end{figure}
The code is openly available at the GitHub repository \url{https://github.com/mattrufolo/ASIA-benchmark}.
For each benchmark we release both the starting code and the code generated by the agent at the end of the search, so that the agent's contribution can be inspected directly.
Re-running the training of the selected model is reproducible, whereas the search itself is not. Indeed, being driven by a stochastic LLM, the same instructions may produce a different sequence of attempts.

Evaluation follows the conventions of each benchmark, which fall into two groups.
Seven benchmarks come with a standardised testing procedure, defined at \url{https://www.nonlinearbenchmark.org/results-reporting}, which fixes the test data and the root mean square error (RMSE) metric and maintains a public leaderboard of published results.
For these benchmarks, Table~\ref{tab:simulation_performance} reports the best model obtained by ASIA (according to the cross-validation criterion) and its test RMSE, and Fig.~\ref{fig:bench_comparison} places this RMSE within the distribution of leaderboard results.
The remaining three benchmarks (Bouc--Wen, WH with process noise, and the Industrial Robot Arm) have no such leaderboard.
For them, we adopted the train/test split and metric used in the respective reference papers and compare in Table~\ref{tab:big_comparison} only against published results obtained under that same protocol. For the Industrial Robot Arm, performance is measured using the normalised root mean square error (NRMSE), defined as
\begin{equation*}
\mathrm{NRMSE}=\sqrt{\frac{\sum_t(y_t-\hat{y}_t)^2}{\sum_t(y_t-\bar{y})^2}},
\end{equation*}
where $\bar{y}$ denotes the mean measured output.

\begin{table}[tbp]
    \centering
    \caption{Simulation RMSE results obtained by ASIA across nonlinear system identification benchmarks. Units follow the convention of each benchmark's original reference. Columns: learning rate (lr), kernel size (k), activation function (f), and hidden size (h).}
    \label{tab:simulation_performance}
    \footnotesize
    \setlength{\tabcolsep}{3pt}
    \begin{tabular}{@{}lllllll@{}}
    \toprule
    Benchmark [unit] & Best method & lr & k & f & h & RMSE \\
    \midrule
    WH [mV] & Grey-WH+GRU residual & 3e-3 & -- & Tanh & 16 & $2.81$ \\
    EMPS [mm] & CfC & 1e-3 & -- & Tanh & [32, 32] & 4.1044 \\
    Silverbox [mV] & LSTM & 3e-3 & -- & Tanh & [64, 64] & [0.91, 3.78, 0.83] \\
    Parallel WH [mV] & Grey-WH & 1e-3 & -- & Tanh & 16 & [2.69, 4.36, 5.43, 10.07, 11.16] \\
    Fine Steering Mirror [$\mu$m] & LSTM & 5e-3 & -- & ReLU & [64] & [0.59, 1.2, 1.8] \\
    CED [ticks/s] & Physics-TCN & 1e-3 & 3 & Tanh & [32, 32] & [0.0956, 0.1003] \\
    F16 [m/s$^2$] & Hybrid TCN & 1e-3 & 5 & Tanh & [64] & [0.09, 0.17, 0.27, 0.05, 0.11, 0.17] \\
    \bottomrule
    \end{tabular}
\end{table}

\begin{table}[tbp]
    \centering
    \caption{Simulation RMSE comparison of ASIA against reported baseline and state-of-the-art results across nonlinear system identification benchmarks. Units follow the convention of each benchmark's original reference. Industrial Robot Arm is evaluated using NRMSE.}
    \label{tab:big_comparison}
    \footnotesize
    \begin{tabular}{@{}lll@{}}
    \toprule
    Benchmark & Algorithm & RMSE \\
    \midrule
    Bouc--Wen [mm] & NFIR~\citep{belz2017automatic} & $16.4\times10^{-5}$ \\
     & NARX~\citep{belz2017automatic} & $17.3\times10^{-5}$ \\
     & dynoNet~\citep{forgione2021dynonet} & $4.52\times10^{-5}$ \\
     & Polynomial~\citep{esfahani2017polynomial} & $1.87\times10^{-5}$ \\
     & ASIA (LSTM, lr: 8e-3, h: [32], f: ReLU) & $9.44\times10^{-5}$ \\
    \midrule
    WH Process-Noise [mV] & STORN~\citep{bayer2014learning} & [0.034, 0.051] \\
     & PNLSS~\citep{paduart2012identification} & [0.022, 0.038] \\
     & VAE-RNN~\citep{fraccaro2018deep} & [0.050, 0.059] \\
     & ASIA (Grey-WH, lr: 1e-3, h: [32, 32], f: Tanh) & [0.016, 0.034] \\
    \midrule
     & & NRMSE \\
    \midrule
    Industrial Robot Arm & Linear SSM~\citep{weigand2023dataset} & 0.825 \\
     & RNN~\citep{strasser2025comparison} & 0.77 \\
     & MLP~\citep{strasser2025comparison} & 0.69 \\
     & TCN~\citep{strasser2025comparison} & 0.72 \\
     & GRU~\citep{strasser2025comparison} & 0.67 \\
     & ASIA (TCN, lr: 5e-4, k: 5, h: [128], f: ReLU) & 0.68 \\
    \bottomrule
    \end{tabular}
\end{table}

Before discussing the individual benchmarks in detail, the first observation worth highlighting is that ASIA almost always returns a model that is competitive with the reported reference results.
It sometimes ranks among the best-performing methods, in other cases among the weaker ones, but across almost every benchmark considered its result remains comparable to the methods proposed in the literature.

Despite this overall consistency, interpreting the agent's results in detail is not straightforward.
For each benchmark, the agent records the rationale behind every modification in the experiment log. However, its reasoning is not always easy to reconstruct in hindsight.
Nevertheless, several recurring patterns emerge across benchmarks and merit separate discussion.

\paragraph{Block-oriented benchmarks.} For block-oriented systems, most notably the Wiener--Hammerstein benchmark, the reported search converged towards a more structured, physics-informed solution: a static MLP sandwiched between two FIR filter blocks implemented as one-dimensional causal convolutions.
We refer to this architecture as ``Grey-WH''. Whenever Grey-WH yielded the best performance, the agent selected an FIR filter length of 64 samples.
One plausible explanation is the relative simplicity of the block-oriented structure: fitting it does not require extensive training, and a satisfactory grey-box fit can typically be obtained well within the one-hour training budget we impose.
As a result, ASIA has enough budget to refine the white-box structure rather than default to a purely black-box alternative.

\paragraph{Benchmarks where the white-box model underperforms.} In benchmarks where the white-box formulation is structurally harder to fit
within the available budget because it requires sequential numerical integration over long horizons, ASIA still attempts to tune it, but ultimately falls
back on black-box alternatives or grey-box variants, which perform better under the imposed time constraints.
Two benchmarks illustrate this behaviour particularly well.

In the \emph{Bouc--Wen} benchmark, faithfully reproducing the white-box model as described in the original reference paper requires numerically integrating the underlying hysteretic dynamics in time.
The agent tested both an RK4 and an explicit Euler discretisation for
this integration step. In both cases the resulting white-box model did
not reach the accuracy of the black-box alternatives within the
one-hour training budget. Consequently, after attempting to optimise the
integration procedure itself, ASIA consistently reverted to black-box
alternatives, which reached better performance within the same budget.
Whether the white-box model would converge to a competitive solution
with a longer budget was not tested.

\begin{figure}[tbp]
    \centering
    \includegraphics[width=0.75\linewidth]{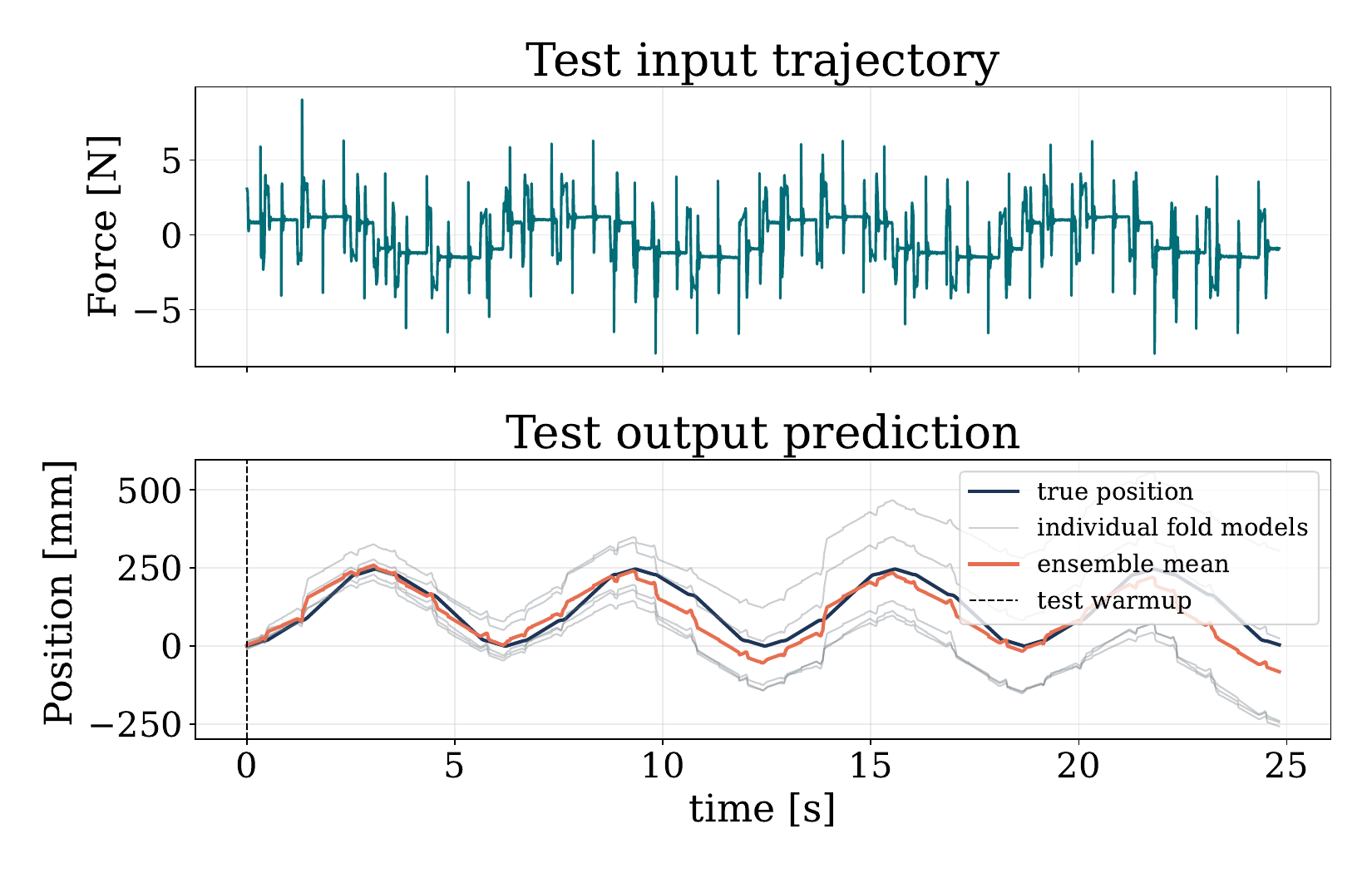}
    \caption{EMPS: test-trajectory position predicted by the white-box model. Each thin line is one cross-validation fold's model; the imperfectly cancelled friction term manifests as an approximately linear drift whose slope differs across folds. The
    ensemble mean (thick line) partially averages out this drift but does not eliminate it, illustrating why the black-box CfC model (Table~\ref{tab:simulation_performance}) is preferred for this benchmark.}
    \label{fig:EMPS_estimation}
\end{figure}

The \emph{EMPS} benchmark exhibits a different failure mode, rooted in the integral nature of the white-box model.
The physical model computes velocity and position by explicitly integrating the estimated net force (applied force minus estimated friction and measurement offset) forward in time.
Because the physical parameters are estimated rather than exact, the force balance is never perfectly satisfied, leaving a small systematic residual.
Integrated over thousands of steps in a free-running simulation, even this residual produces the approximately linear drift visible in Fig.~\ref{fig:EMPS_estimation}.
The drift is present in all cross-validation folds, with its slope changing from fold to fold, and ultimately degrades the performance of the white-box model relative to black-box alternatives, which are not constrained by the same integral structure.
Indeed, as shown in Table~\ref{tab:simulation_performance}, the best model found by ASIA on this benchmark was a closed-form continuous-time network (CfC)~\citep{hasani2022closed}.

The computational bottleneck observed for the \emph{Bouc--Wen} recurs on the \emph{F16} and \emph{Industrial Robot Arm} benchmarks, where training is slow because each simulation requires sequential, per-time-step numerical integration. In both cases ASIA
instead converges to a dilated causal-convolutional (TCN) architecture
(for F16, as a residual correction on top of the physics model,
Table~\ref{tab:simulation_performance}), approaching the best result on both benchmarks.

\begin{figure}[tbp]
    \centering
    \includegraphics[width=0.75\linewidth]{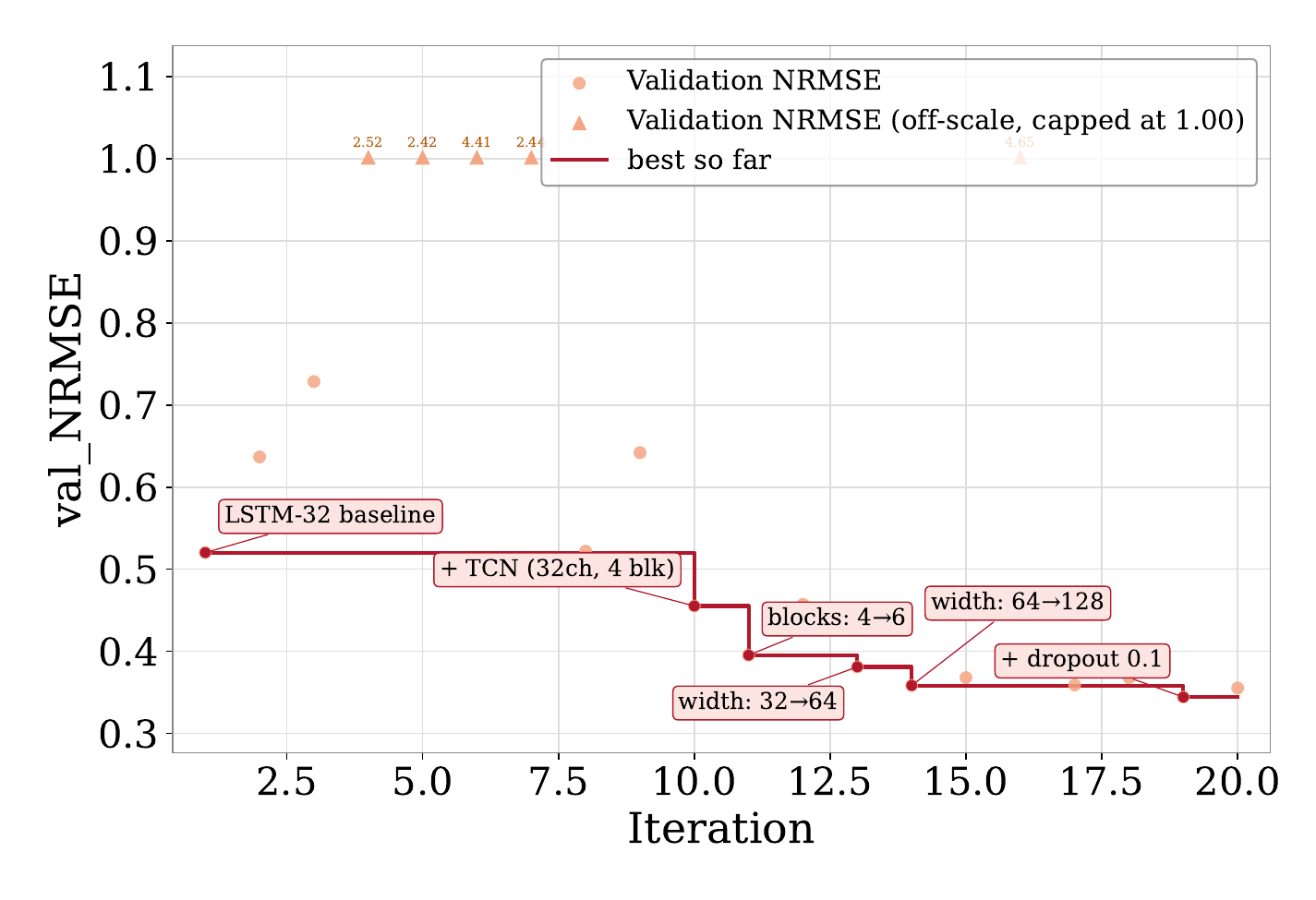}
    \caption{Industrial Robot Arm: Normalised validation RMSE vs iterations of
    ASIA. RMSE obtained at each iteration (point) and best value achieved
    up to that iteration (line). Annotated tags mark the main modifications
    introduced where a new best is reached.}
    \label{fig:search_curve}
\end{figure}

On the \emph{Industrial Robot Arm} benchmark, the same computational-budget limitation
pattern is directly observable in the search trace in Fig.~\ref{fig:search_curve}. The starting
configuration, a single-layer LSTM with 32 hidden units, reached a
validation NRMSE of 0.520. A short sweep over the remaining plain recurrent
families (GRU, vanilla RNN) confirmed the LSTM as the strongest of the
three. The agent then
turned to a white-box rigid-body model of the arm's joints, including a
hard-switching Coulomb-plus-viscous friction term; both a pure
explicit-Euler integration and a residual LSTM-corrected (grey-box) variant of this model were tested, and both converged to a validation NRMSE between 2.4 and 2.5, roughly five times worse than the LSTM baseline.
In the logs, the agent attributed this partly to the per-epoch cost of the
per-timestep integration loop: within the same one-hour budget, the
LSTM baseline completed nearly 20{,}000 epochs, whereas the
Euler-integrated white-box model completed only a few thousand. Whether
a longer budget would have closed the gap remains unclear, as the
white-box runs showed both continued improvement and early signs of
plateauing. Replacing Euler with RK4 made the result worse (NRMSE
4.41), since its higher per-step cost reduced the completed epochs to
under 1{,}500, so the additional integration accuracy did not pay off
within the budget.
With the white-box family abandoned, the agent introduced a dilated causal-convolutional (TCN) architecture, immediately obtaining a new best of 0.455.
The following iterations refined this architecture along
independent axes: network depth (new best 0.395 at six residual blocks,
regressing at eight), channel width (0.381 at 64 channels, 0.358 at 128
channels, regressing at 256), and finally dropout regularisation (final
best 0.344 at a rate of 0.1), while kernel-size and learning-rate
variations produced no further gain, indicating that the search had found a
strong configuration among those explored. The final retained model is
therefore a purely black-box, six-block, 128-channel TCN with a dropout
rate of 0.1, requiring no physics backbone.
On the test trajectory, the retained model reaches an NRMSE of 0.683 ($R^2=52.9\%$); per-joint test $R^2$ was already consistent across the arm's six joints once the TCN family had been fully
widened, improving further as depth, width and dropout were refined into the final configuration reported in Table~\ref{tab:big_comparison}.

\paragraph{Fine Steering Mirror.} The Fine Steering Mirror was the only benchmark on which ASIA did not obtain competitive performance.
This may seem surprising given that one of the baselines is a linear time-invariant state-space model, whereas ASIA's search focused mainly on gradient-trained recurrent architectures.
A possible explanation lies in the nature of the benchmark itself: it is high-order (28 relevant states) and sharply resonant.
The only two reference results available were obtained via frequency-domain subspace identification rather than backpropagation through time.
Learning multiple sharp oscillatory resonances with gradient descent is a well-documented challenge for recurrent models: for linear systems, such resonances correspond to complex-conjugate eigenvalue pairs near the unit circle, and the associated vanishing/exploding gradient problem~\citep{pascanu2013difficulty} is known to hinder learning of exactly this kind of long-lived, weakly-damped temporal structure.
To avoid biasing the autonomous search towards the methods reported in the literature, the task description provided to ASIA did not mention the possibility of frequency-domain identification.
Although ASIA could in principle discover and adopt such an approach autonomously, doing so requires a more substantial methodological shift than modifying a model architecture or training procedure.
Within the limit of 20 runs, imposed to keep each search within about one day of computation, the agent did not make this shift.

\section{Conclusion}
This paper evaluated the Autonomous System Identification Agent (ASIA) on ten nonlinear system identification benchmarks under a fixed search protocol and computational budget.
Across systems with markedly different dynamics, ASIA autonomously proposed model architectures and training procedures ranging from physics-informed and grey-box structures to black-box neural networks.
The resulting models achieved performance competitive with the state of the art on nearly all benchmarks, demonstrating the adaptability of the framework without benchmark-specific tuning of the search procedure.

The search trajectories also revealed recurring modelling patterns.
ASIA favoured structured grey-box models when the available physical description was tractable, but shifted towards black-box or hybrid architectures when fitting the physics-based model was computationally expensive or difficult to optimise.
The Fine Steering Mirror was the only benchmark on which ASIA did not obtain competitive performance. This result is consistent with the known difficulty of fitting high-order, sharply resonant dynamics using gradient-based recurrent models.
Overall, these results indicate that agentic search is a promising approach to nonlinear system identification and can explore model structures and training strategies beyond those conventionally considered for a given problem.

Current research activities are focused on building a structured knowledge base from ASIA's search trajectories across different benchmarks, capturing both successful and unsuccessful modelling decisions. A meta-level version of ASIA could leverage this accumulated experience when addressing new identification problems, thereby reducing the number of experimental trials required and using the available computational budget more effectively.

\section*{Acknowledgements}
The activities of Marco Forgione have been supported by HASLER STIFTUNG under the project ARCADE: Agentic Research for Controller Architecture Discovery and Evaluation.

\section*{Declaration of generative AI and AI-assisted technologies in the writing process}
This work explicitly investigates the use of generative AI technologies for
research. The proposed framework is itself based on autonomous AI agents used to generate, modify, and
execute training code during the experiments reported in the paper. In
addition, during the preparation of the manuscript, the authors used Claude
to support text refinement. However, the overall research questions,
experimental design, and methodological structure were conceived by the
authors. All content generated with the support of generative AI was
reviewed, validated, and edited by the authors.

\bibliographystyle{plainnat}
\bibliography{references}

\end{document}